\pdfoutput=1
\documentclass[lettersize,journal]{IEEEtran}
\usepackage[T1]{fontenc}
\usepackage{amsmath,amsfonts}
\usepackage{algorithmic}
\usepackage{algorithm}
\usepackage{array}
\usepackage[caption=false,font=normalsize,labelfont=sf,textfont=sf]{subfig}
\usepackage{textcomp}
\usepackage{stfloats}
\usepackage{url}
\usepackage{verbatim}
\usepackage{graphicx}
\usepackage{booktabs}
\usepackage{cite}
\begin{document}

\title{STORM: Semantic Topological Object Retrieval and Mapping using Vision-Language Models}

\author{Iván del Pino, Anaís Garrell, and Alberto Sanfeliu%
\thanks{All the authors are with the Institut de Rob\`otica i Inform\`atica Industrial, CSIC-UPC, Llorens i Artigas 4-6, 08028 Barcelona, Spain.}%
\thanks{Corresponding author: {\tt\small ivan.del.pino@upc.edu}.}%
\thanks{This work was supported by the European project TORNADO with grant number HORIZON-CL4-2024-DIGITAL-EMERGING-01-101189557.}
}

\maketitle

\begin{abstract}
Open-vocabulary 3D scene graphs enable rich semantic querying, yet while they excel in simulation, they remain fragile in physical deployments. Dense geometric-semantic fusion tightly couples open-set features with metric geometry, leaving representations vulnerable to real-world localization noise, depth artifacts, and segmentation errors. These unmodeled perturbations trigger cascading metric failures---such as depth smearing and entity duplications---compromising map reliability under non-ideal conditions. To address these limitations, we present Semantic Topological Object Retrieval and Mapping (STORM), a novel viewpoint-centric paradigm that shifts focus from noise-sensitive 3D object reconstructions to a decoupled, topological memory anchored to observation poses. STORM organizes spatial knowledge into a hierarchical scene graph, enabling fine-grained disambiguation of similar objects through surrounding context and spatial relationships. Given an open-vocabulary query, an embedding-driven Retrieval-Augmented Generation (RAG) engine with adaptive query expansion resolves spatial intent into a navigation waypoint. Upon arrival, an in-situ VLM re-detection loop locks onto the target instance to establish a reliable staging pose for downstream controllers. Across real-world evaluations (spanning six VLM backbones) and the ScanNet benchmark, STORM substantially outperforms dense geometric-semantic baselines in mapping fidelity and Object Density Ratio (ODR) while constructing spatial graphs an order of magnitude faster. Furthermore, under severe viewpoint perturbations, camera orientation offsets, and terminal positioning tolerances, our framework maintains remarkably robust visual re-detection, demonstrating high operational resilience for embodied AI and mobile robotics.
\end{abstract}


\section{Introduction}

While classical Simultaneous Localization and Mapping (SLAM) constructs precise metric maps, it inherently lacks high-level semantic understanding, and early deep-learning approaches remained constrained to closed-set object classes \cite{wang2024survey}. Recently, Vision-Language Models (VLMs) and Large Language Models (LLMs) have enabled open-set zero-shot inference \cite{zhang2024vision}, facilitating rich spatial representations such as Semantic Scene Graphs \cite{bae2022survey}. However, effectively integrating foundational models into resilient, real-world mobile robotics pipelines remains an open challenge.

Recent state-of-the-art methods attempt to fuse semantics with low-level metric geometry to construct dense open-vocabulary representations. For instance, ConceptGraphs \cite{gu2024conceptgraphs} employs a tracking-by-detection scheme: projecting 2D semantic masks onto RGB-D point clouds, associating objects via embedding similarities, and constructing scene graphs enriched with VLM captions and 3D bounding boxes. Similarly, OmniMap \cite{deng2025omnimap} leverages Gaussian Splatting and voxel grids for spatial-semantic integration.

While these geometric-first approaches excel in high-fidelity simulation environments, such as Replica \cite{straub2019replica}, they remain fragile during physical deployments. Object-centric 3D mapping is acutely vulnerable to real-world uncertainties, including RGB-D depth noise, edge smearing, imperfect segmentation, and pose estimation noise or inter-frame registration errors. Consequently, estimated 3D bounding boxes frequently suffer from severe spatial distortion, depth smearing, and phantom instance duplication.

\begin{figure}[t]
\centering
\includegraphics[width=\linewidth, height=7.4cm, keepaspectratio=false]{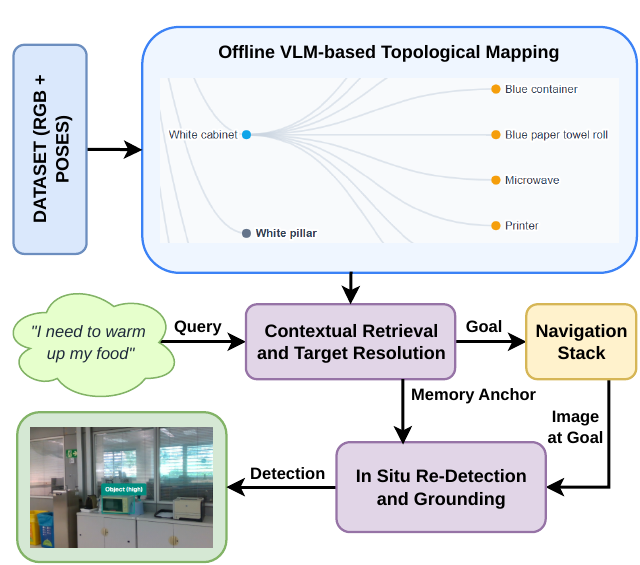}
\caption{\textbf{Overview of STORM.} Given RGB-pose data, STORM constructs a lightweight hierarchical graph without dense 3D reconstruction. An unconstrained query (e.g., \textit{``I need to warm up my food''}) is resolved to a target topological node, dispatching the navigation stack to its registered observation pose. Upon arrival, an \textit{In Situ Re-Detection} loop uses the node's semantic description as a \textit{Memory Anchor} to lock onto the target 2D bounding box in the live image.}
\label{fig:teaser}
\end{figure}

To address these limitations, we introduce a viewpoint-centric mapping strategy that departs from noise-sensitive three-dimensional geometric reconstruction in favor of a topological representation grounded in spatial memory. In physical deployments, continuously estimating explicit six-degree-of-freedom global object poses presents significant operational challenges under minor displacements and sensor noise. Furthermore, metric 3D bounding boxes do not directly yield feasible navigation goals, as a mobile platform requires a reachable, collision-free observation pose rather than a coordinate situated within an object's physical volume.

Instead, our method anchors spatial memory to the robot pose from which a target object was most favorably observed. This observation pose constitutes a reliable, physically realizable navigation goal, establishing advantageous operating conditions---such as an unobstructed line of sight and an appropriate interaction distance---for initializing downstream tasks, including in situ visual re-detection.

Building upon these principles, we present \textbf{STORM} (Semantic Topological Object Retrieval and Mapping). Unlike dense 3D reconstruction-based methods \cite{gu2024conceptgraphs, werby2024hovsg, jiang2025dualmap} or flat pose-memory graphs \cite{chang2024goat}, STORM structures spatial knowledge into an adaptive $N$-level topological-semantic spatial hierarchy. While sharing the concept of topo-semantic memory with schema-based frameworks like \cite{loo2025open}, STORM distinctively bypasses explicit topological connectivity graphs and pre-defined environmental schemas by anchoring hierarchical nodes directly to viable historical observation poses, thereby preserving spatial context with minimal overhead. By decoupling high-level semantic reasoning from 3D metric reconstruction, STORM performs object tracking and data association entirely in the image domain. This circumvents the vulnerabilities associated with depth sensor noise, edge artifacts, and calibration errors. Consequently, STORM is localization- and platform-agnostic, constructing hierarchical semantic maps over arbitrary positioning backends (e.g., 3D/2D SLAM or Visual Odometry) by querying only the robot pose associated with keyframe images. Furthermore, by processing sparse, semantically informative keyframes rather than continuous RGB-D streams, STORM dramatically reduces computational overhead, constructing spatial graphs up to an order of magnitude faster than dense 3D baselines.

The main contributions of this work are the following:
\begin{itemize}
    \item \textbf{STORM}, a viewpoint-centric semantic mapping framework for open-vocabulary object retrieval that decouples semantic reasoning from 3D object reconstruction, linking $N$-level topological-semantic spatial hierarchies directly to historical observation poses for navigation.
    \item A lightweight, human-editable topological-semantic spatial hierarchy serialized as a compact JSON structure (e.g., $<100$~KB for typical ScanNet scenes) that anchors target instances directly to favorable historical observation poses without 3D mesh or point cloud generation.
    \item An efficient image-domain VLM-driven tracking-by-prompting and LLM consolidation pipeline operating over sparse keyframes, enabling spatial scene graph construction up to an order of magnitude faster than dense baselines.
    \item Extensive evaluations on a real-world robot dataset (across six VLM backbones) and the ScanNet benchmark, demonstrating that STORM outperforms dense 3D baselines in object-level mapping fidelity and Object Density Ratio (ODR), while providing robust open-query target resolution and precise in situ visual re-detection across viewpoint perturbations and navigation positioning offsets.
\end{itemize}

\section{Related Work} \label{sec:related_work}

\subsection{Open-Vocabulary Hierarchical Scene Graphs and Semantic Mapping}

Integrating Vision-Language Models (VLMs) into robotic mapping has transformed spatial representations from closed-set categorical labels to open-vocabulary features \cite{zhang2024vision}. Early approaches projected CLIP embeddings \cite{radford2021learning} into 2D maps or 3D voxel grids \cite{huang2023vlmaps}, enabling zero-shot spatial queries. Subsequent object-centric frameworks such as ConceptGraphs \cite{gu2024conceptgraphs} abstract scenes into 3D scene graphs to estimate 6-DoF bounding boxes. Building upon this, hierarchical models like HOV-SG \cite{werby2024hovsg} organize extracted entities into multi-level spatial structures from broad regions down to manipulable objects, while DualMap \cite{jiang2025dualmap} employs a dual-level representation combining a global abstract map with a local concrete 3D map for dynamic environments. To avoid dense 3D reconstructions, alternative paradigms rely on abstract spatial representations; for instance, Open Scene Graphs \cite{loo2025open} introduces schema-driven topological scene graphs, and osmAG-LLM \cite{xie2026osmag} leverages text-based topometric area graphs for LLM reasoning over mapped or missing objects.

While 3D metric-based frameworks \cite{gu2024conceptgraphs, werby2024hovsg, jiang2025dualmap} demonstrate impressive zero-shot retrieval \cite{straub2019replica}, they share a fundamental architectural constraint: the tight coupling of semantic features with metric 3D geometry. Consequently, map fidelity is strictly bounded by 3D reconstruction quality, where depth artifacts and pose estimation noise cause boundary distortion and high computational latency. On the other hand, non-metric topometric representations \cite{loo2025open, xie2026osmag} bypass 3D reconstruction but depend on pre-defined environment schemas or prior floorplan polygons, restricting zero-shot adaptation to unstructured scenes. In contrast, STORM eliminates both 3D metric reconstruction and prior topometric schemas by structuring spatial knowledge directly from raw RGB keyframes into an adaptive $N$-level topological-semantic hierarchy anchored to historical observation poses.

\subsection{Pose-Associated Visual Memory and Reconstruction-Free Navigation}

To bypass noise-sensitive metric reconstructions, recent paradigms store posed visual keyframes or viewpoint graphs as actionable spatial memory rather than explicit geometric maps. For instance, VLPG-Nav \cite{arul2024vlpg} constructs visual-language pose graphs linking camera views to textual embeddings for object framing, GOAT \cite{chang2024goat} maintains persistent instance-level multimodal memory across multiple viewpoints for lifelong navigation, and Memory Over Maps \cite{zhou2026memory} explicitly avoids 3D reconstruction by retrieving posed visual keyframes to localize target objects on demand.

While these reconstruction-free approaches demonstrate the advantage of viewpoint-centric representations over dense 3D maps, they exhibit key structural limitations. VLPG-Nav and GOAT operate over flat pose graphs, lacking hierarchical spatial abstractions (such as containment, support surfaces, or room contexts) necessary to disambiguate visually similar entities in complex scenes. Conversely, Memory Over Maps retrieves unorganized keyframes without constructing a persistent, queryable scene graph. STORM bridges this gap by unifying lightweight keyframe pose anchoring with an explicit $N$-level topological-semantic hierarchy via zero-shot image-domain tracking, cross-keyframe LLM consolidation, and Memory-Anchored in-situ re-detection.

\section{Methodology}
\label{sec:methodology}

This section details the STORM framework, a viewpoint-centric mapping strategy that decouples image-domain semantic reasoning from 3D metric geometry. Rather than fusing noisy point clouds, STORM grounds Vision-Language Model (VLM) knowledge into a lightweight hierarchical scene graph. Nodes in this representation encapsulate semantic entities anchored to historical robot observation poses, while edges encode qualitative spatial topology (i.e., hierarchical containment and support relations rather than metric object coordinates). Fine-grained spatial context between surrounding objects is embedded directly within node metadata, maintaining a low-complexity tree structure optimized for downstream retrieval.

Crucially, STORM remains localization- and platform-agnostic by storing suitable observation poses in its map to re-detect and initiate an approach maneuver toward every mapped object. Operationally, these poses enter the pipeline directly as odometry from the robot's localization backend during mapping, and are subsequently output as navigation goals for the navigation stack during retrieval (e.g., planar $SE(2)$ waypoints or full $SE(3)$ poses), delegating trajectory planning to the underlying navigation stack rather than maintaining explicit pose-to-pose reachability edges.

\begin{figure*}[t]
    \centering
    \includegraphics[width=\textwidth]{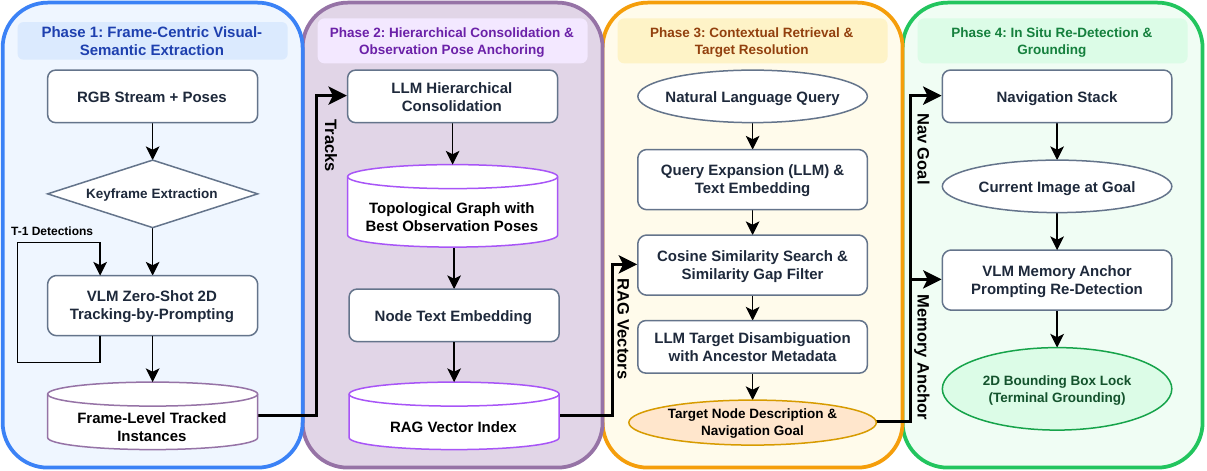}
    \caption{\textbf{Complete STORM System Architecture.} The framework processes raw sensor streams through four decoupled phases: (\textbf{Phase 1}) Frame-centric VLM tracking extracts frame-level tracked object instances; (\textbf{Phase 2}) LLM-driven hierarchical consolidation resolves fragmented instance IDs, structures hierarchical spatial inclusion, and anchors optimal observation poses, generating a node-level RAG index; (\textbf{Phase 3}) Natural language queries are expanded and filtered via dynamic similarity gaps for target node disambiguation using ancestor information; and (\textbf{Phase 4}) The navigation stack dispatches the robot to the target pose, where an in-situ VLM re-detection loop uses the Memory Anchor to achieve terminal 2D bounding-box locking.}
    \label{fig:system_overview}
\end{figure*}

As illustrated in Fig.~\ref{fig:system_overview}, the STORM architecture is organized into two distinct macro-stages spanning four phases:
\begin{itemize}
    \item \textbf{Offline Graph Construction (Phases 1--2):} During mapping, the robot processes sparse keyframes to extract frame-level tracked object instances via zero-shot VLM tracking (\textbf{Phase 1: Frame-Centric Visual-Semantic Extraction}). It then resolves fragmented instance IDs across re-observations, consolidating these visual detections into a unified hierarchical topological graph anchored to historical observation poses (\textbf{Phase 2: Hierarchical Consolidation and Observation Pose Anchoring}).
    \item \textbf{Online Target Retrieval and Grounding (Phases 3--4):} Given an open-vocabulary query, an embedding-driven RAG pipeline resolves the target topological node into a physical navigation pose (\textbf{Phase 3: Contextual Retrieval and Target Resolution}). Upon arrival, an in-situ VLM re-detection loop visually locks onto the target instance (\textbf{Phase 4: In Situ Re-Detection and Grounding}).
\end{itemize}

\subsection{Phase 1: Frame-Centric Visual-Semantic Extraction}
\label{subsec:phase1}

The objective of Phase 1 is to process the sensory stream (posed RGB images) and extract viewpoint-invariant semantic observations without requiring 3D point-cloud reconstruction. To eliminate redundant data, incoming frames are filtered via pose-based keyframing, triggering extraction only when the robot's pose undergoes significant translation or rotation. 

For each keyframe, a high-parameter Vision-Language Model (VLM) (Gemini 3.1 Pro Preview by default, with six VLM backbones ablated in Section~\ref{subsec:exp_mapping}) with strict JSON schema enforcement converts unstructured pixel data into structured semantic representations. To maintain temporal object continuity across keyframes, STORM introduces a \textit{Zero-Shot Image-Domain Tracking-by-Prompting} mechanism. For a keyframe at time $t$, the VLM receives the current RGB image ($I_t$), the preceding keyframe ($I_{t-1}$), alongside the list of detected object instances from $t-1$. The model explicitly evaluates instance persistence: re-assigning the existing tracking identifier (e.g., \textit{obj\_4}) or instantiating a new sequential ID when a novel object enters the field of view. While this image-domain tracking maintains local persistence, any temporary tracking breaks or duplicate IDs resulting from transient occlusions in Phase 1 are systematically merged during the global LLM consolidation in Phase 2.

To ensure a robust conversion of frame-by-frame information into a global topological map in Phase 2, prompt execution is constrained by forbidding view-centric descriptions (e.g., \textit{left}, \textit{right}) and enforcing a minimum constraint of at least three spatial references per object for instance disambiguation (e.g., \textit{beneath the window}, \textit{in front of the grey wall}, \textit{between the microwave and the water dispenser}).

For each view of an object, the VLM---taking into account a textual description of the robot if provided---assigns a heuristic staging score ($\mathcal{M}_{obs} \in \{\textit{high}, \textit{medium}, \textit{low}, \textit{occluded}, \textit{unreachable}\}$) to each observation pose. While the robot observation pose itself is guaranteed to be navigable by construction (having been physically traversed during mapping), $\mathcal{M}_{obs}$ acts as a visual staging prior that evaluates line-of-sight and foreground clearance from RGB cues to provide a wide convergence basin for downstream visual servoing or manipulation. Guided by explicit prompt rubrics, a \textit{high} score requires an unobstructed view free of visible intermediate obstacles (e.g., chairs, bins) at a favorable viewing angle, \textit{medium} or \textit{low} scores reflect oblique angles or partial clutter, and \textit{occluded} or \textit{unreachable} flag targets blocked by obstacles or located out of workspace reach (e.g., ceiling-mounted fixtures).

Ultimately, Phase 1 outputs an ordered array of independent \textit{Frame-Centric} JSON objects that are subsequently processed in Phase 2 to generate the final topological map.

\subsection{Phase 2: Hierarchical Consolidation and Observation Pose Anchoring}
\label{subsec:phase2}

Phase 1 produces rich frame-centric semantic observations, but only as time-sliced, partial views. In Phase 2, these frame-level JSON descriptors are merged into a single, unified hierarchical scene graph with duplicates removed and spatial context consolidated.

To prevent context window saturation and attention degradation during LLM reasoning, STORM adopts a \textit{Context Constriction} strategy. Before prompting, Phase 1 outputs are temporarily stripped of non-essential metric and heuristic metadata, supplying the LLM with only the minimal semantic information required for consolidation: frame IDs, object descriptions, and spatial contexts. This streamlined representation allows the LLM to efficiently re-associate fragmented tracks, eliminate duplicates, and construct the spatial containment hierarchy without attention loss.

Configured for structural reasoning, the LLM (Gemini 3.1 Pro Preview by default, or the corresponding backbone in Table~\ref{tab:mapping_metrics}) organizes the environment into an adaptive $N$-level hierarchical spatial tree rooted at a global \textit{Environment} node. While terminal nodes---termed \textit{Leaf Objects}---represent fine-grained physical entities, any node within the hierarchy can serve as a retrieval target depending on the query's granularity (e.g., targeting a \textit{Bed} for high-level intent versus a specific \textit{Cushion} resting upon it). The depth of the tree is inherently dynamic: intermediate levels accommodate macro-spatial abstractions (e.g., \textit{Building}, \textit{Floor}, \textit{Room}) as well as functional support surfaces and receptacles (e.g., \textit{Desk}, \textit{Cabinet}). Consequently, an object node can hang directly from a spatial region (e.g., \textit{Room} $\rightarrow$ \textit{Trash Bin}) or be nested under a parent entity (e.g., \textit{Room} $\rightarrow$ \textit{Bed} $\rightarrow$ \textit{Cushion}). To prevent LLM hallucinations when disambiguating visually similar macro-spaces (e.g., identical corridors or offices), top-level spatial boundaries can be deterministically bootstrapped from dataset directory hierarchies during data ingestion.

To preserve spatial discriminability without diluting vector representations during similarity search, hierarchical ancestor paths are retained as node metadata rather than embedded directly into vector space. This ancestor context is dynamically injected into the LLM post-retrieval to disambiguate candidate instances during target resolution. Furthermore, to recover from tracking losses across non-continuous keyframes (e.g., an object exiting and re-entering the FOV), or to resolve duplicate identities created by missed 2D VLM detections in Phase 1, the LLM performs \textit{Semantic Cross-Keyframe Consolidation}. By evaluating semantic congruence, spatial reference overlaps (e.g., shared support surfaces or neighboring anchors), and frame-level scene descriptions, the LLM systematically merges fragmented observations of the same physical entity into a unified canonical map node while aggregating their observed keyframe histories.

Once observations are consolidated, the system selects the \texttt{best\_observation\_frame\_id} for each entity via a score-prioritized greedy scheme ($\textit{high} > \dots > \textit{unreachable}$). Finally, to eliminate LLM spatial hallucinations, STORM executes \textit{Observation Pose Anchoring}. Traversing the topological tree, the system deterministically maps every \texttt{best\_observation\_frame\_id} back to the Phase 1 database, re-associating the nodes with their exact registered observation poses. High-dimensional text embeddings (generated via the text-embedding model \texttt{gemini-embedding-2-preview} rather than CLIP projections) are then generated for each node's consolidated local semantic metadata---while preserving its ancestor hierarchy as attached metadata---and indexed into a vector database, yielding a spatially grounded topological memory ready for online retrieval.

\subsection{Phase 3: Contextual Retrieval and Target Resolution}
\label{subsec:phase3}

Once Phase 2 consolidates the hierarchical scene graph, Phase 3 maps unconstrained natural language queries to physical navigation goals via a Retrieval-Augmented Generation (RAG) pipeline over topological nodes. To minimize computational latency and context window overhead, Phase 3 executes a three-stage retrieval pipeline supported by an autonomous proxy recovery mechanism:

\textbf{1) Query Expansion and Intent Extraction:} Human commands are often colloquial or task-oriented, lacking direct lexical overlap with mapped entity names (e.g., \textit{``I need to warm up my food''}). To minimize LLM inference overhead and latency, STORM triggers an LLM-based Query Expansion (using Gemini 3.1 Pro Preview) under a \textit{Lazy Expansion} policy: expansion is executed if and only if (i) the raw vector retrieval yields low confidence (top cosine score $s_{\text{top}} < 0.62$) or (ii) the input query is short or abstract ($\le 4$ words, indicating generic task intent). Conversely, when a descriptive query ($> 4$ words) achieves high direct vector confidence ($s_{\text{top}} \ge 0.62$), Query Expansion is bypassed. When triggered, the LLM expands the prompt with task-relevant synonyms and expected object categories (e.g., \textit{``microwave, oven, food heater''}), widening the semantic footprint for downstream matching.

\textbf{2) Dynamic Context Filtering via Similarity Gaps:} Rather than retrieving a fixed top-$K$ candidate set (which introduces uninformative context in sparse environments), STORM computes cosine similarity between the query embedding (generated via \texttt{gemini-embedding-2-preview}) and all node-level text embeddings in the RAG index, identifying the largest relative score drop-off (retaining at least $K_{\min}=4$ candidates before truncating at the steepest adjacent drop $\Delta s \ge 0.02$). This adaptive similarity gap isolates high-confidence candidates while pruning irrelevant context.

\textbf{3) Target Disambiguation and Goal Resolution:} The filtered candidate subset is provided to the LLM (Gemini 3.1 Pro Preview) to select the node that best matches the user's intent. Because each candidate retains its ancestor metadata path (e.g., \textit{Kitchen} $\rightarrow$ \textit{Counter} $\rightarrow$ \textit{Microwave}), the model disambiguates between identical visual instances based on hierarchical spatial context. Once selected, the system retrieves the target's \texttt{best\_observation\_frame\_id} and extracts its associated registered observation pose (e.g., an $SE(2)$ waypoint or $SE(3)$ pose), converting the abstract query into a concrete navigation goal.

\textbf{4) Proxy Recovery Mechanism:} When a requested object is absent from the topological map, an autonomous fallback protocol is triggered. Instead of returning an execution failure, the LLM evaluates the scene context to select the most plausible spatial \textit{proxy} location (e.g., routing to the \textit{kitchen counter} when asked for an \textit{apple}). This yields a physically viable waypoint for downstream in-situ visual re-detection rather than causing a hard system halt.

\subsection{Phase 4: In Situ Re-Detection and Grounding}
\label{subsec:phase4}

Phase 3 isolates the target topological node and dispatches the navigation stack to its registered best observation pose. However, localization noise or standard goal-acceptance tolerances in autonomous navigation stacks can induce viewpoint perturbations, causing the live camera frame captured upon arrival to differ from the historical reference keyframe. To bridge offline topological memory with live observation, Phase 4 executes an \textit{In Situ Re-Detection} loop using a zero-shot VLM (Gemini 3.1 Pro Preview) for terminal target verification and 2D bounding-box locking. To prevent open-vocabulary hallucinations in cluttered scenes, the system uses the retrieved node's rich context description as a \textit{Memory Anchor}. Rather than querying generic categorical nouns (e.g., \textit{``find a mug''}), the live VLM is explicitly prompted with spatial reference points to target the exact instance. By directing the model's visual attention, the Memory Anchor enables accurate disambiguation among visually similar objects and robust re-detection of entities partially outside the field of view (FOV)---a capability empirically validated in Section~\ref{subsec:exp_redetection}.

Upon capturing a live RGB frame at the navigation goal, the model processes the query and returns a structured JSON payload containing target presence (\textit{boolean}), normalized 2D bounding-box coordinates, detection confidence, and a brief explanatory justification.

\section{Experimental Evaluation}
\label{sec:experiments}

We evaluate the proposed STORM framework across three core operational capabilities to validate its performance and robustness in unconstrained real-world and benchmark environments: 
\textbf{(A)~Topological Mapping and Consolidation:} Assessing object-level extraction fidelity (Precision, Recall, F1-score, and Object Density Ratio across six VLM backbones and the ScanNet benchmark) and computational efficiency relative to dense 3D mapping baselines;
\textbf{(B)~Contextual Retrieval and Target Resolution:} Evaluating node selection accuracy across varying levels of query abstraction; and
\textbf{(C)~In Situ Re-Detection and Grounding:} Assessing terminal bounding-box grounding under different severities of viewpoint perturbations. Full-stack integration on a mobile robot is demonstrated in the accompanying multimedia video.

\subsection{Topological Mapping vs. Dense 3D Scene Graphs}
\label{subsec:exp_mapping}

To evaluate the accuracy and efficiency of STORM's mapping pipeline, we collected a real-world dataset using a mobile robot navigating a cluttered laboratory. The robot executed an orbital trajectory centered around a primary workspace node, keeping the central structure in view while background elements---including office furniture, drones, mobile bases, and kitchen appliances---dynamically entered and exited the Field of View (FOV). Kinematic keyframe selection ($\Delta d = 1.5\,\text{m}, \Delta\theta = 20^\circ$) was naturally driven by rotational changes along the orbit, yielding a sparse set of 35 RGB keyframes. Ground truth (GT) was established by manually annotating 69 distinct physical objects across the sequence.

Evaluation was performed at two granularities: \textbf{object-level} entity extraction and \textbf{keyframe tracking persistency} (multi-view association). At the object level, True Positives (TP) reflect GT entities associated with predicted nodes, False Positives (FP) represent hallucinated or duplicated nodes, and False Negatives (FN) correspond to missed GT objects, verified via semantic embedding similarity and human inspection, alongside the Object Density Ratio ($\text{ODR} = (\text{TP}+\text{FP})/\text{GT}$, ideal $= 1.0$). \textbf{Keyframe tracking persistency} metrics evaluate temporal tracking continuity of consolidated map entities across sparse keyframes: \textit{Tracking Recall} measures intersecting keyframe IDs across matched TP entities divided by cumulative GT keyframe appearances (implicitly penalizing missed views), while \textit{Tracking Precision} divides this total by aggregate predicted keyframe associations (penalizing false frame assignments).

We benchmarked STORM against ConceptGraphs \cite{gu2024conceptgraphs}, a state-of-the-art dense 3D open-vocabulary scene graph baseline. To isolate topological architecture gains from base VLM capabilities, ConceptGraphs' backend was upgraded to utilize the identical high-parameter VLM (Gemini 3.1 Pro Preview) employed by STORM, while additionally evaluating STORM across six diverse VLM backbones (spanning OpenAI, open-weight Qwen3.5 MoE, and Google Gemini families) to assess backbone robustness. To provide ConceptGraphs with an optimal operational regime without overwhelming compute, its input was pre-filtered via RTAB-Map's keyframe selection mechanism to 218 RGB-D frames. In contrast, STORM operated purely on 35 sparse RGB keyframes without depth images or 3D point-cloud merging.

\begin{table*}[t]
\centering
\caption{Mapping Performance and Runtime Benchmarking: Dense 3D Baseline vs. STORM across VLM Backbones (Laboratory Dataset, GT: 69 Objects; 218 RGB-D Keyframes for ConceptGraphs vs. 35 RGB Keyframes for STORM).}
\label{tab:mapping_metrics}
\resizebox{\textwidth}{!}{%
\begin{tabular}{lccccccccccccc}
\toprule
& \multicolumn{7}{c}{\textbf{Object-Level Entity Extraction}} & \multicolumn{3}{c}{\textbf{Keyframe Tracking Persistency}} & \multicolumn{3}{c}{\textbf{Phase Latency \& Total Runtime}} \\
\cmidrule(lr){2-8} \cmidrule(lr){9-11} \cmidrule(lr){12-14}
\textbf{Framework -- VLM Backbone} & \textbf{Prec. ($\uparrow$)} & \textbf{Rec. ($\uparrow$)} & \textbf{F1 ($\uparrow$)} & \textbf{ODR ($\rightarrow 1.0$)} & \textbf{TP ($\uparrow$)} & \textbf{FP ($\downarrow$)} & \textbf{FN ($\downarrow$)} & \textbf{Prec. ($\uparrow$)} & \textbf{Rec. ($\uparrow$)} & \textbf{F1 ($\uparrow$)} & \textbf{$t_{\text{P1}}$ (s/KF)} & \textbf{$t_{\text{P2}}$ (s)} & \textbf{$T_{\text{total}}$} \\
\midrule
ConceptGraphs~\cite{gu2024conceptgraphs} -- Gemini 3.1 Pro Prev. (218 RGB-D) & 65.4\% & 49.3\% & 56.2\% & 0.75 & 34 & 18 & 35 & -- & -- & -- & $>80.0$ & -- & $>5.0$\,h \\
\midrule
STORM -- GPT-4o$^{\dagger}$ & \textit{100.0\%} & 10.1\% & 18.4\% & 0.10 & 7 & \textit{0} & 62 & 59.7\% & 14.2\% & 23.0\% & \textit{7.5} & \textit{10.1} & \textit{4.5\,min} \\
STORM -- Qwen3.5-397B-A17B & 64.3\% & 52.2\% & 57.6\% & 0.81 & 36 & 20 & 33 & 59.6\% & 49.1\% & 53.8\% & 154.2 & 169.6 & 92.8\,min \\
STORM -- Gemini 3.8 Flash & 94.3\% & 47.8\% & 63.5\% & 0.51 & 33 & \textbf{2} & 36 & 95.8\% & 47.3\% & 63.3\% & \textbf{24.5} & \textbf{105.3} & \textbf{16.0\,min} \\
STORM -- Gemini 3.1 Pro Prev. & 84.4\% & 78.3\% & 81.2\% & \textbf{0.93} & 54 & 10 & 15 & 91.0\% & 65.0\% & 75.8\% & 46.5 & 152.5 & 29.7\,min \\
STORM -- GPT 6.1 Terra & 90.3\% & 81.2\% & 85.5\% & 0.90 & 56 & 6 & 13 & 94.9\% & \textbf{75.9\%} & 84.4\% & 29.5 & 133.0 & 19.4\,min \\
\textbf{STORM -- Gemini 4 Argon} & \textbf{96.7\%} & \textbf{84.1\%} & \textbf{89.9\%} & 0.87 & \textbf{58} & \textbf{2} & \textbf{11} & \textbf{96.2\%} & 75.4\% & \textbf{84.6\%} & 61.3 & 122.5 & 37.7\,min \\
\bottomrule
\multicolumn{14}{l}{\footnotesize \textbf{Bold} indicates best performance among functional map configurations (Recall $>45\%$). $^{\dagger}$GPT-4o exhibits severe under-detection (only 7/69 objects recalled) despite low latency.} \\
\multicolumn{14}{l}{\footnotesize \textbf{Keyframe Tracking Persistency}: Multi-view association accuracy of consolidated objects across the 35 keyframes. $t_{\text{P1}}$: Mean Phase 1 latency per keyframe; $t_{\text{P2}}$: Single-pass Phase 2 consolidation latency.}
\end{tabular}%
}
\end{table*}

\begin{table}[t]
\centering
\caption{ScanNet Subset Evaluation \& Object Density Ratio ($\text{ODR} \rightarrow 1.00$; STORM with GPT 6.1 Terra).}
\label{tab:scannet_compact}
\resizebox{\columnwidth}{!}{%
\begin{tabular}{lccccc}
\toprule
\textbf{Method / Scene} & \textbf{Rec. (\%)} & \textbf{Prec. (\%)} & \textbf{F1 (\%)} & \textbf{ODR (In-GT)}$^{\dagger}$ & \textbf{ODR (Unfilt.)}$^{\ddagger}$ \\
\midrule
HOV-SG~\cite{werby2024hovsg} & -- & -- & -- & \multicolumn{2}{c}{20.34} \\
ConceptGraphs~\cite{gu2024conceptgraphs} & -- & -- & -- & \multicolumn{2}{c}{6.97} \\
DualMap~\cite{jiang2025dualmap} & -- & -- & -- & \multicolumn{2}{c}{2.56} \\
\midrule
STORM -- \texttt{scene0011\_00} & 91.3 & 30.9 & 46.2 & 2.96 & 3.83 \\
STORM -- \texttt{scene0050\_00} & 87.0 & 58.8 & 70.2 & 1.48 & 4.26 \\
STORM -- \texttt{scene0231\_00} & 60.0 & \textbf{90.7} & 72.2 & 0.66 & \textbf{2.25} \\
STORM -- \texttt{scene0378\_00} & \textbf{97.2} & 89.7 & \textbf{93.3} & \textbf{1.08} & 3.03 \\
STORM -- \texttt{scene0518\_00} & 94.4 & 68.0 & 79.1 & 1.39 & 5.44 \\
\midrule
\textbf{STORM (Pooled / Micro)} & \textbf{80.0} & \textbf{63.2} & \textbf{70.6} & \textbf{1.27} & \textbf{3.27} \\
\textbf{STORM (5-Scene Mean)} & \textbf{86.0} & \textbf{67.6} & \textbf{72.2} & \textbf{1.51} & \textbf{3.76} \\
\bottomrule
\multicolumn{6}{l}{\footnotesize $^{\dagger}\text{ODR (In-GT)} = (\text{TP}+\text{FP})/\text{GT}$ audited strictly on ScanNet GT classes.} \\
\multicolumn{6}{l}{\footnotesize $^{\ddagger}\text{ODR (Unfilt.)}$ upper bound including all 330 unannotated fine-grained objects.}
\end{tabular}%
}
\end{table}

As shown in Table~\ref{tab:mapping_metrics}, under the exact same VLM backbone (Gemini 3.1 Pro Preview), STORM achieves an object-level \textbf{F1-score of 81.2\%}, outperforming ConceptGraphs (56.2\%) despite processing over six times fewer frames (tracking persistency metrics are non-applicable to ConceptGraphs due to its continuous 3D extent representation). Specifically, across the 35 orbital keyframes, Phase 1 extracts $675$ raw frame-level detections grouped into $122$ local track IDs (pre-consolidation $\text{ODR} = 1.77$ due to FOV re-entries), which Phase 2's cross-keyframe consolidation merges into $64$ canonical object nodes ($54$ TPs, $10$ FPs; post-consolidation $\text{ODR} = 0.93$). Qualitative inspection reveals that ConceptGraphs suffers from depth smearing and point-cloud merging artifacts inherent to noisy sensor data (e.g., erroneously assigning a 3.7\,m bounding box to a small bin due to background point blending, which absorbs small items into background geometry and lowers Recall to $49.3\%$ and ODR to $0.75$). By decoupling semantic reasoning from dense 3D reconstruction, STORM avoids volumetric merging failures and spatial hallucinations. Moreover, our VLM backbone ablation demonstrates that STORM's hierarchical consolidation generalizes robustly across modern multimodal reasoners: while early models like GPT-4o suffer from severe under-detection in cluttered scenes ($\text{Recall} = 10.1\%$), open-weight Qwen3.5-397B ($57.6\%$ F1) already surpasses the dense 3D baseline, and frontier models further elevate object-level performance to \textbf{85.5\% F1} (GPT 6.1 Terra) and \textbf{89.9\% F1} (Gemini 4 Argon, with $96.7\%$ Precision and only $2$ FPs), while achieving up to \textbf{84.6\% F1} in multi-keyframe tracking persistency and an ODR close to unity ($0.87$--$0.93$).

Beyond mapping accuracy, the framework architectures exhibit a stark contrast in computational and infrastructure requirements. While this runtime comparison reflects two distinct architectural and input regimes (local 3D registration over 218 RTAB-Map RGB-D keyframes vs. cloud RGB inference over 35 wide-baseline keyframes), it highlights the practical deployability of topological mapping: ConceptGraphs requires heavy local GPU resources to run per-frame segmentations (SAM) and feature extractions (CLIP) across 218 RGB-D keyframes, followed by 3D point-cloud registration, resulting in an end-to-end processing time exceeding \textbf{5 hours} even after RTAB-Map keyframe pre-filtering. In contrast, STORM eliminates local high-VRAM GPU requirements and 3D fusion overhead by offloading frame-centric and hierarchical reasoning to cloud-based VLM queries. Operating on only 35 RGB keyframes, Phase 1 perception latency averages $24.5$--$61.3$\,s per keyframe across competitive backbones, while Phase 2 global topological consolidation requires a single inference pass of $105.3$--$152.5$\,s ($<2.6$\,min). Consequently, STORM completes full spatial graph construction in \textbf{16.0 to 37.7 minutes} (achieving $85.5\%$ F1 in \textbf{19.4 minutes} with GPT 6.1 Terra and $81.2\%$ F1 in \textbf{29.7 minutes} with Gemini 3.1 Pro), achieving an order-of-magnitude reduction in total processing time.

\textbf{Comparison on ScanNet Benchmark Subset:} To evaluate map compactness against open-vocabulary 3D mapping baselines, we test STORM (using GPT 6.1 Terra for its optimal accuracy--latency trade-off in Table~\ref{tab:mapping_metrics}) on the five ScanNet sequences (\texttt{0011}, \texttt{0050}, \texttt{0231}, \texttt{0378}, \texttt{0518}) benchmarked in HOV-SG~\cite{werby2024hovsg}, ConceptGraphs~\cite{gu2024conceptgraphs}, and DualMap~\cite{jiang2025dualmap} via the Object Density Ratio ($\text{ODR} = N_{\text{pred}}/N_{\text{GT}}$, ideal $= 1.00$). Because ScanNet annotations only capture coarse room furniture ($165$ non-structural instances across the $5$ scenes) and omit fine-grained manipulable items, over $53\%$ of STORM's detections ($330$ of $623$ nodes, with $84$ structural elements) correspond to real small objects (e.g., cups, outlets, price tags, folders) unannotated in the 3D mesh. Since multi-view duplicates among these unannotated items cannot be audited against ScanNet GT, Table~\ref{tab:scannet_compact} reports both the audited In-Vocabulary ODR ($\text{TP}+\text{FP}$ over ScanNet GT classes) and the conservative Unfiltered Foreground ODR (including all $330$ out-of-GT fine-grained detections). Within the ScanNet vocabulary, STORM achieves $86.0\%$ macro Recall ($97.2\%$ in \texttt{0378}, $94.4\%$ in \texttt{0518}), $72.2\%$ F1, and an In-GT ODR of $1.51$ ($1.27$ pooled), outperforming all three 3D baselines in node compactness. Even under the conservative Unfiltered ODR upper bound ($3.27$ pooled / $3.76$ macro), STORM reduces node fragmentation by $>5\times$ compared to HOV-SG ($20.34$) and $\sim 2\times$ compared to ConceptGraphs ($6.97$), remaining competitive with DualMap ($2.56$). Furthermore, the two extreme scenes highlight the trade-offs of purely topological VLM mapping: in \texttt{0011} ($\text{ODR}=2.96$), re-observing $10$ identical conference chairs from multiple viewpoints without 3D voxel merging causes instance duplication, whereas in \texttt{0231} ($\text{ODR}=0.66$, Precision $=90.7\%$), STORM semantically groups $14$ contiguous kitchen cabinet modules into $3$ functional containers. Ultimately, the absence of fine-grained object annotations in ScanNet underscores the necessity of our dedicated laboratory manipulation benchmark (Table~\ref{tab:mapping_metrics}).

\subsection{Contextual Retrieval and Target Resolution Evaluation}
\label{subsec:exp_retrieval}

To evaluate the retrieval and target resolution capabilities of Phase 3 independently of upstream mapping omissions (Phases 1 and 2), queries for Tiers 1--3 were synthesized directly from the entities populated within STORM's constructed topological map and audited for target validity. This guarantees target presence when evaluating semantic reasoning, preventing false retrieval penalties caused by unmapped objects. Conversely, Tier 4 explicitly targets objects absent from the map to assess proxy recovery. In total, $N=100$ LLM-synthesized queries ($25$ per tier) emulating natural human commands were benchmarked across four semantic complexity tiers:
\textbf{Tier 1} (Explicit object naming), \textbf{Tier 2} (Functional/physical affordances), \textbf{Tier 3} (Complex situational reasoning), and \textbf{Tier 4} (Out-of-Distribution / unmapped targets requiring proxy recovery).

Table~\ref{tab:retrieval_metrics} summarizes the ablation study across pipeline configurations and context window scales ($\text{Top-}K$), highlighting three critical insights:

\textbf{1) Context Window Sensitivity ($\text{Top-}K$ Starvation vs. Noise):} Restricting retrieval context to $K \le 3$ starves the reasoning LLM of spatial context, causing Tier 4 proxy recovery to collapse from 88.0\% to 32.0\%. Conversely, over-expanding the window to $K=20$ introduces clutter, degrading implicit reasoning (Tier 2 drops from 88.0\% to 84.0\%).

\textbf{2) Dynamic Context Sizing via Similarity Gaps:} Rather than relying on a static $K$, STORM's similarity-gap filter adaptively truncates the context window at the point of maximum semantic drop-off ($\sim9.6$ nodes on average, parameterized by $\text{Min}=4, \text{Drop}=0.02$). This dynamic mechanism modulates prompt payload based on scene density, matching the accuracy of the optimal manual $\text{Top-}10$ baseline (94.7\% T1--T3 avg, 88.0\% OOD) without rigid contextual overheads.

\textbf{3) Efficiency and Focus of Adaptive Query Expansion:} Unconditional Query Expansion (\textit{Eager QE}) incurs a significant latency penalty (7.93\,s) due to redundant LLM calls. Crucially, forcing expansion on unambiguous queries generates extraneous synonyms and tangential semantic links, distracting spatial reasoning and dropping Tier 4 proxy recovery to 84.0\%. In contrast, STORM's \textit{Adaptive (Lazy) QE} selectively triggers expansion only under low-confidence or abstract queries ($s_{\text{top}} < 0.62$ or $\le 4$ words, as detailed in Section~\ref{subsec:phase3}). This targeted strategy preserves focus on key spatial anchors, achieving peak OOD proxy recovery (\textbf{96.0\%}) while reducing target resolution latency by \textbf{30.8\%} (5.49\,s).

\begin{table}[t]
\centering
\caption{Retrieval Engine Sensitivity to Context Window Size ($\text{Top-}K$) and Query Expansion Strategy}
\label{tab:retrieval_metrics}
\resizebox{\columnwidth}{!}{%
\begin{tabular}{l c c c c}
\toprule
\textbf{Configuration / Pipeline} & \textbf{T1--T3 Avg.} & \textbf{Tier 4 (OOD)} & \textbf{Avg. Nodes} & \textbf{Latency} \\
\midrule
Standard RAG ($\text{Top-}10$, No Recovery) & 94.7\% & 0.0\% & 10.0 & \textbf{2.91\,s} \\
\midrule
RAG + Recovery ($\text{Top-}1$) & 76.0\% & 32.0\% & 1.0 & 4.22\,s \\
RAG + Recovery ($\text{Top-}3$) & 84.0\% & 44.0\% & 3.0 & 3.88\,s \\
RAG + Recovery ($\text{Top-}10$) & 94.7\% & 88.0\% & 10.0 & 3.75\,s \\
RAG + Recovery ($\text{Top-}20$) & 94.7\% & 84.0\% & 20.0 & 3.93\,s \\
\midrule
RAG + Dynamic Gap Filter + Recovery & 94.7\% & 88.0\% & 9.6 & 3.87\,s \\
\textbf{STORM (Adaptive QE) [Ours]} & 94.7\% & \textbf{96.0\%} & 9.5 & 5.49\,s \\
STORM (Unconditional QE) & \textbf{96.0\%} & 84.0\% & 9.2 & 7.93\,s \\
\bottomrule
\end{tabular}%
}
\end{table}

\subsection{In Situ Re-Detection and Grounding under Viewpoint Misalignment}
\label{subsec:exp_redetection}

Phase 4 bridges the topological graph with real-time robotic execution. However, localization noise and standard goal-acceptance tolerances in physical navigation stacks induce viewpoint perturbations, meaning the robot's actual terminal pose often exhibits camera orientation and translational offsets relative to the registered keyframe pose. To systematically evaluate the robustness of our \textit{In Situ Re-Detection} algorithm against spatial displacements, we leveraged continuous trajectory data from the laboratory dataset.

For this experiment, we selected the $M = 54$ True Positive (TP) objects correctly identified in the hierarchical map, setting the \texttt{best\_observation\_frame\_id} as the reference origin. We extracted every subsequent frame where the target remained visible, calculating relative translational ($\Delta d$) and rotational ($\Delta \theta$) camera offsets. Each query frame was classified into three mutually exclusive viewpoint perturbation tiers by worst-case offset: \textbf{Low} ($\Delta d < 0.5\,\text{m}$ and $\Delta \theta < 15^\circ$), \textbf{Severe} ($\Delta d \ge 1.0\,\text{m}$ or $\Delta \theta \ge 30^\circ$), and \textbf{Moderate} (all intermediate offsets where $0.5\,\text{m} \le \Delta d < 1.0\,\text{m}$ or $15^\circ \le \Delta \theta < 30^\circ$).

To evaluate the impact of the semantic \textit{Memory Anchor}, we benchmarked single-pass re-detection success rates across two configurations using Gemini 3.1 Pro Preview, as detailed in Table~\ref{tab:redetection_drift_benchmark}: a \textit{Naive Baseline} prompted solely with generic class labels (e.g., \textit{``Find the red mug''}), and \textit{STORM (Ours)}, which injects the structured hierarchical memory anchor synthesized during Phase 2. A re-detection is classified as successful if the model returns \texttt{present: true} and its predicted 2D bounding box encloses the exact target physical instance (audited across all $N=236$ frames).

\begin{table}[t]
\centering
\caption{Visual Re-Detection Performance under Viewpoint Perturbations}
\label{tab:redetection_drift_benchmark}
\resizebox{\columnwidth}{!}{%
\begin{tabular}{l c cc cc c c}
\toprule
\textbf{Perturbation Tier} & \textbf{Queries} & \multicolumn{2}{c}{\textbf{Naive (Label)}} & \multicolumn{2}{c}{\textbf{STORM (Ours)}} & \textbf{Gain} & \textbf{Latency} \\
\cmidrule(lr){3-4} \cmidrule(lr){5-6}
(Range Thresholds) & ($N$) & Hits & Acc. & Hits & Acc. & ($\Delta\%$) & (s) \\
\midrule
Low ($<0.5$\,m, $<15^\circ$) & 17 & 17 & 100.0\% & 17 & \textbf{100.0\%} & \textbf{+0.0\%} & 3.48 \\
Moderate ($0.5$--$1.0$\,m, $15$--$30^\circ$) & 107 & 90 & 84.1\% & 104 & \textbf{97.2\%} & \textbf{+13.1\%} & 3.80 \\
Severe ($\ge1.0$\,m, $\ge30^\circ$) & 112 & 101 & 90.2\% & 109 & \textbf{97.3\%} & \textbf{+7.1\%} & 3.78 \\
\midrule
\textbf{Overall Dataset} & \textbf{236} & \textbf{208} & \textbf{88.1\%} & \textbf{230} & \textbf{97.5\%} & \textbf{+9.4\%} & \textbf{3.77} \\
\bottomrule
\multicolumn{8}{l}{\footnotesize Evaluated on $M = 54$ mapped True Positive objects across $N = 236$ test frame queries.}
\end{tabular}%
}
\end{table}

\textbf{Qualitative Analysis and Failure Mode Disambiguation:} An offline audit inspecting all $N=236$ visual grounding predictions revealed two primary failure modes in the Naive Baseline that are eliminated by STORM's Memory Anchor:

\textbf{1) Partial Visibility, Object Scale, and Edge Truncation:} Along the orbital trajectory, distant background objects (which project at smaller pixel scales) sweep rapidly across the image plane under camera rotation: they frequently appear partially truncated near frame borders in the Moderate tier---causing Naive accuracy to drop to $84.1\%$---before exiting the FOV entirely. Consequently, the Severe tier is naturally dominated by closer, central-workspace objects that remain visible across wide angles ($90.2\%$ Naive accuracy). While the Naive Baseline misses small or edge-truncated targets due to low visual saliency, STORM's spatial memory injection (e.g., \textit{``located near the water dispenser, facing the gray wall''}) directs zero-shot visual attention to localized frame regions, maintaining robust detection across both regimes ($97.2\%$ and $97.3\%$).

\textbf{2) Semantic Instance Disambiguation:} In cluttered scenes with duplicate item classes (e.g., identical cardboard boxes), the Naive Baseline exhibits non-deterministic selection, frequently grounding the wrong instance. In contrast, STORM leverages hierarchical spatial relationships (\textit{``cardboard box on top of the white shelf, adjacent to the humanoid robot''}) to uniquely ground the intended target node.

\textbf{Comparison with 3D Scene Graph Representations:} State-of-the-art 3D visual-language graphs (e.g., ConceptGraphs) exhibit fundamental limitations during spatial grounding. First, node representations are often constrained to flat class labels, causing re-detection accuracy to collapse to our Naive Baseline. Second, edge generation in 3D scene graphs relies on rigid bounding-box overlap heuristics. Under navigation positioning misalignments and sensor noise, 3D bounding boxes artificially inflate, causing spurious spatial intersections that trigger severe LLM hallucinations---such as inferring that a humanoid robot standing \textit{in front of} a closed cabinet is actually \textit{inside} it.

By decoupling semantic context from dense 3D mesh reconstruction, STORM grounds rich, multi-relational natural language descriptions directly into the VLM. This bypasses geometric merging artifacts, achieving \textbf{97.3\%} grounding accuracy even under severe viewpoint perturbations ($\Delta d \ge 1.0$\,m, $\Delta \theta \ge 30^\circ$).

\section{Conclusions and Future Work}
\label{sec:conclusions}

In this letter, we presented STORM, a lightweight, hardware-agnostic framework that decouples open-vocabulary semantic reasoning from dense geometric 3D reconstruction. By shifting the mapping paradigm from noise-sensitive 3D point cloud aggregation to a viewpoint-centric spatial memory anchored by favorable observation poses, STORM circumvents depth noise, volumetric smearing, and camera orientation misalignments. Empirical evaluations demonstrate that STORM achieves an $81.2\%$ F1 mapping score under the same VLM backbone (and up to $89.9\%$ F1 across frontier models)---outperforming dense 3D baselines ($56.2\%$) while constructing spatial graphs an order of magnitude faster, and reducing node fragmentation on ScanNet ($\text{ODR}=1.27$ pooled / $1.51$ mean in-GT). Furthermore, our online retrieval and grounding pipelines maintain a $96.0\%$ Out-of-Distribution proxy recovery rate and a $97.5\%$ overall visual re-detection accuracy ($97.3\%$ under severe viewpoint perturbations).

Despite these capabilities, STORM currently assumes a static world between mapping runs, relies on single-shot navigation goals, and focuses exclusively on inanimate physical entities. Our future work follows four primary avenues:

(i)~\textbf{Lifelong Mapping and Temporal Memory:} extending STORM into a continuous spatial-temporal memory that updates dynamic nodes over time; 
(ii)~\textbf{History-Aware Active Recovery:} leveraging spatial history to sequentially explore secondary candidate locations when targets are missing upon arrival; 
(iii)~\textbf{Closed-Loop Manipulation and Social Navigation:} feeding 2D visual groundings into visual-servoing controllers while integrating dynamic human tracking for socially aware navigation; and 
(iv)~\textbf{Large-Scale Multi-Zone Deployment:} scaling topological routing, distributed retrieval, and spatial reasoning across expansive healthcare facilities comprising multiple wards and corridors.

\bibliographystyle{IEEEtran}
\bibliography{references}

\end{document}